\documentclass[11pt]{article}

\usepackage[letterpaper,margin=1in]{geometry}
\usepackage[T1]{fontenc}
\usepackage{amsmath,amsthm}
\IfFileExists{newtxmath.sty}{\usepackage{newtxtext,newtxmath}}{\usepackage{mathptmx}\usepackage{amssymb}}
\usepackage{bm}
\usepackage{booktabs,array,graphicx}
\usepackage[dvipsnames]{xcolor}
\usepackage{microtype}
\usepackage{etoolbox}
\usepackage{algorithm,algorithmic}
\usepackage{url}
\makeatletter
\renewcommand\section{\@startsection{section}{1}{\z@}{-2.6ex plus -.6ex minus -.2ex}{1.3ex plus .2ex}{\normalfont\large\bfseries}}
\renewcommand\subsection{\@startsection{subsection}{2}{\z@}{-2.0ex plus -.5ex minus -.2ex}{0.9ex plus .2ex}{\normalfont\normalsize\bfseries}}
\makeatother

\newtheoremstyle{serthm}{0.8em}{0.8em}{\itshape}{}{\bfseries}{.}{.5em}{}
\theoremstyle{serthm}
\newtheorem{lemma}{Lemma}
\newtheorem{theorem}{Theorem}
\newtheorem{proposition}{Proposition}

\usepackage[numbers,sort&compress]{natbib}

\usepackage[hidelinks,
            pdftitle={SER-RS: Selection-Evidence Recycling for Randomized Smoothing},
            pdfauthor={Jong-Ik Park, Shreyas Chaudhari, Jose M. F. Moura, Carlee Joe-Wong}]{hyperref}

\newcommand{\Prb}{\mathbb P}\newcommand{\1}{\mathbf1}
\providecommand{\E}{\mathbb{E}}

\providecommand{\Cert}{\textsc{Certified}}
\providecommand{\Below}{\textsc{Below Target}}

\newif\ifarxiv\arxivtrue%
\newcommand{\rev}[1]{#1}%
\newcommand{\coderepo}{}

\title{\vspace{-1.5em}\textbf{SER-RS: Selection-Evidence Recycling\\ for Randomized Smoothing}}
\author{Jong-Ik Park \qquad Shreyas Chaudhari \qquad Jos\'e M.\ F.\ Moura \qquad Carlee Joe-Wong\\[0.4em]
\normalsize Department of Electrical and Computer Engineering\\Carnegie Mellon University\\[0.2em]
\normalsize\texttt{jongikp@andrew.cmu.edu}}
\date{}

\begin{document}
\maketitle
\vspace{-1.5em}

\begin{abstract}
\noindent Randomized smoothing (RS) certifies that a classifier's prediction is unchanged within an $\ell_2$ radius, but requires many forward passes under Gaussian noise.
Standard RS uses one set of noisy predictions to select a class and a fresh set to certify it, and discards the selection set because a bound for a class chosen from the data would be biased.
Sequential methods shorten certification to a few thousand samples on average but still discard the selection set, which can make up half of all forward passes.
We propose SER-RS, which stops early like sequential methods and also reuses the selection set.
For a target radius fixed in advance, SER-RS accumulates evidence that stays valid at every sample size and stops once it can claim that the radius is certified or that it cannot be.
To make this reuse valid, it corrects the evidence for the choice of class by a factor that depends only on the number of classes.
A false claim then has probability at most $\alpha$ for any selection rule, and the certificate is unchanged.
On CIFAR-10, Speech Commands, and ESC-50, SER-RS uses 0.2--29.7\% fewer forward passes on average than the same method without reuse, with 99.97\% identical outcomes.

\ifdefempty{\coderepo}{}{\par\medskip\noindent\textbf{Code:} \url{\coderepo}}
\end{abstract}

\section{Introduction}
\label{sec:intro}
Small, carefully designed changes to an input can change a neural network's prediction~\cite{szegedy2014intriguing}, and many empirical defenses were later broken by adapted attacks~\cite{carlini2017towards,athalye2018obfuscated}.
Robustness certificates address this by guaranteeing that the prediction cannot change under any perturbation up to a stated size.
Randomized smoothing (RS)~\cite{lecuyer2019pixeldp,li2019additive,cohen2019smoothing}, a common way to obtain them, classifies many Gaussian-noisy copies of the input and returns the most frequent class. It applies to any classifier and scales to large networks, including on audio~\cite{olivier2021sequential,park2026representation}.
Its certificate depends on the probability $p_A$ that a copy is classified as the top class $A$, estimated at one forward pass per copy.

The standard RS procedure~\cite{cohen2019smoothing} draws $n_0$ noisy copies, the selection samples, to choose $A$ and $n$ fresh copies to bound $p_A$. It discards the selection samples because its bound is valid only for a class and a sample size fixed in advance (Sec.~\ref{sec:background}).
Sequential methods have reduced $n$ by orders of magnitude by stopping once the evidence suffices~\cite{voracek2024estimation,olivier2021sequential,haltfast2026}. They keep the two stages, however, so the discarded $n_0$ samples, once negligible, are now a large share of the forward passes.

We propose SER-RS, which certifies a target radius fixed in advance and does two things the standard procedure cannot. It stops as soon as the samples show whether the input is certified at that radius, and it reuses the selection samples.
To stop early, we use evidence that stays valid at any sample size, called anytime-valid, as recent sequential methods do.
Reusing the selection samples is harder. 
The class $A$ was chosen \emph{because} its count was high, so that count overstates $p_A$.
We show that dividing anytime-valid evidence by the number of classes removes this bias, and that no correction is needed for evidence that the target radius is \emph{not} met.

Our contributions are the following.\par
\noindent$\bullet$\enspace \rev{A new mixing rule, SER-RS, that reuses the selection samples and keeps the CP guarantee for any choice of $A$ and any stopping rule} (Theorem~\ref{thm:valid}).\par
\noindent$\bullet$\enspace An analysis showing that SER-RS keeps the guarantee of the standard procedure and that the only trade-off is a slightly looser bound at any given sample size (Secs.~\ref{sec:eproc} and~\ref{sec:theory}).\par
\noindent$\bullet$\enspace Experiments on CIFAR-10, Speech Commands and ESC-50 showing 0.2--29.7\% fewer forward passes than the same method without reuse, with 99.97\% identical outcomes.

In the following sections, Sec.~\ref{sec:background} states the problem, Sec.~\ref{sec:related} reviews related work, Secs.~\ref{sec:method} and~\ref{sec:theory} present SER-RS and its guarantees, Sec.~\ref{sec:experiments} reports experiments, and Sec.~\ref{sec:conclusion} concludes.

\section{Background and Problem Formulation}
\label{sec:background}

\subsection{Randomized smoothing and the CP certificate}
\label{sec:setup}
Let the base classifier $f:\mathbb R^d\to\{1,\dots,K\}$ be a fixed neural network with $K$ classes, $\mathbf x\in\mathbb R^d$ the input to certify and $\sigma>0$ the noise scale. Draw $\epsilon_i\sim\mathcal N(0,\sigma^2I)$ independently and set $Z_i=f(\mathbf x+\epsilon_i)$. The $Z_i$ are i.i.d.\ on $\{1,\dots,K\}$, and $p_c=\Prb(Z_i=c)$ is the probability that a noisy copy of $\mathbf x$ is labeled $c$. Each $Z_i$ requires one forward pass through $f$, so the number of samples drawn is the number of forward passes.

The smoothed classifier is $g(\mathbf x)=\arg\max_c p_c$. \emph{Certifying} $\mathbf x$ means proving that $g$ keeps its prediction under every perturbation up to a stated size.
If $p_A>\tfrac12$ for a class $A$, then $g(\mathbf x+\delta)=A$ for all $\|\delta\|_2<\sigma\Phi^{-1}(p_A)$, where $\Phi^{-1}$ is the inverse of the standard Gaussian distribution function $\Phi$~\cite{cohen2019smoothing}.
We say that $g$ is \emph{robust at radius $R$} when this holds for all $\|\delta\|_2<R$.
The radius grows with $p_A$, but $p_A$ is unknown. A certificate must therefore work from a lower bound $\underline p$ on $p_A$ computed from the samples and report the smaller radius $\sigma\Phi^{-1}(\underline p)$. The certificate is \emph{valid} if
\begin{equation}
\Prb(\underline p>p_A)\le\alpha ,
\label{eq:cp}
\end{equation}
that is, if the bound exceeds the true value with probability at most $\alpha$. 
The certificate uses no other property of $\underline p$. Any rule whose reported $\underline p$ satisfies \eqref{eq:cp} therefore gives an equally valid certificate, whatever sample size it stops at.

The standard RS procedure~\cite{cohen2019smoothing}, which we call the \emph{CP procedure} after the bound it uses, first draws $n_0$ samples and selects the most frequent class $A$. It then draws $n$ fresh samples and counts the \emph{hits}, the fresh samples with $Z_i=A$, so that the hit count is $S\sim\mathrm{Bin}(n,p_A)$. It sets $\underline p$ to the Clopper--Pearson (CP) lower bound~\cite{clopper1934binomial}, the $\alpha$-quantile of $\mathrm{Beta}(S,\,n-S+1)$ (zero if $S=0$), which satisfies \eqref{eq:cp}, and reports the radius $\sigma\Phi^{-1}(\underline p)$ if $\underline p>\tfrac12$.
The CP bound satisfies \eqref{eq:cp} only for a sample size fixed in advance and a class fixed before those samples are drawn, which is why the $n$ samples must be fresh. This restriction wastes forward passes in two ways.
Every input requires all $n$ fresh samples, however clear its outcome, and the $n_0$ selection samples, used to choose $A$, cannot enter $\underline p$ and are discarded.

\subsection{Fixed-target certification and design requirements}
\label{sec:question}
We fix a target radius $R_0>0$ before sampling, the perturbation size the prediction must withstand, and let $\tau=\Phi(R_0/\sigma)\in(\tfrac12,1)$.
By Sec.~\ref{sec:setup}, $\mathbf x$ is certified at radius $R_0$ exactly when $\underline p\ge\tau$, and whether this certificate is correct depends on the unknown $p_A$.
If $p_A>\tau$, then $g$ predicts $A$ and is robust at radius $R_0$. If $p_A<\tau$, then $\mathbf x$ cannot be certified at $R_0$ and further samples are wasted on it.
Since $p_A$ is never observed, a procedure can only bound it from the samples and make one of two \emph{claims}, either of which can be wrong. It claims \Cert\ ($p_A>\tau$) once a lower bound exceeds $\tau$ and \Below\ ($p_A<\tau$) once an upper bound falls below $\tau$\rev{, in which case $\mathbf x$ cannot be certified for $A$ at $R_0$}.
If its budget of $n$ post-selection samples runs out while $\tau$ still lies between the two bounds, which happens when $p_A$ is close to $\tau$, it makes no claim. At $p_A=\tau$ neither claim is true, so any claim there is an error. We require
\begin{equation}
\Prb(\Cert, p_A\le\tau)+\Prb(\Below, p_A\ge\tau) \le \alpha .
\label{eq:valid}
\end{equation}
The CP procedure fits this form. It returns \Cert\ exactly when $\underline p\ge\tau$ after all $n$ samples and never returns \Below. Its only possible error is $\underline p\ge\tau>p_A$, which has probability at most $\alpha$ by \eqref{eq:cp}.
It cannot stop early, because \eqref{eq:cp} holds only at the preset sample size. Recomputing the bound after every sample and stopping at the first $\underline p\ge\tau$ gives up to $n$ chances for a false certificate, and Sec.~\ref{sec:experiments} measures an error rate of $34\alpha$ for this rule.
Choosing the stopping time from the data is a selection, like choosing $A$ for its high count, and the CP bound does not account for it.
Avoiding both the full $n$ and the discarded $n_0$ while keeping \eqref{eq:valid} leads to three requirements, of which the CP procedure meets only R2.\par
\noindent\textbf{R1 (stop early).} Draw samples one at a time and stop as soon as a claim is established.\par
\noindent\textbf{R2 (no knowledge of $p_A$).} The procedure may not depend on the unknown $p_A$, so the same evidence must work for every input.\par
\noindent\textbf{R3 (use every sample).} Every sample, including the $n_0$ selection samples, may contribute evidence.\par

\section{Related Work}
\label{sec:related}
SER-RS changes only the statistical test applied to the samples. It can therefore be combined with methods that improve the classifier or the noise distribution~\cite{salman2019smoothadv,yang2020shapes,horvath2022boosting,carlini2023free,jeong2023multiscale}. We organize the remaining work around the requirements of Sec.~\ref{sec:question}.

\textit{\textbf{Fixed budget.}} Randomized CP~\cite{voracek2024estimation}, double sampling~\cite{li2022double} and input-specific sampling (ISS)~\cite{chen2022iss} tighten the bound or reduce the number of samples. All three keep the two-stage procedure of Sec.~\ref{sec:setup}, which fixes this number in advance and discards the selection samples. Hence none of them meets R1 or R3.

\textit{\textbf{Stopping early (R1).}} Confidence sequences and e-processes are valid at every sample size at once~\cite{howard2020chernoff,ramdas2023game}, so the number of samples may depend on the data. For Bernoulli data they are built from nonnegative supermartingales, either by choosing the alternative hit rate from past samples~\cite{waudbysmith2024betting,ryu2024gambling} or by averaging likelihood ratios over it~\cite{howard2020chernoff}, as Sec.~\ref{sec:eproc} does.
They have been applied to RS certification~\cite{voracek2024estimation,olivier2021sequential,haltfast2026} using only the samples drawn after selection, so they meet R1 but not R3.

\textit{\textbf{Reusing the selection samples (R3).}} Testing a hypothesis chosen from the data requires a multiplicity correction, and e-values admit such corrections after selection~\cite{xu2024}. Neither result has been applied to the selection step of RS, and neither uses a property specific to this setting. SER-RS uses the fact that at most one class can have $p_c\ge\tau>\tfrac12$, so \Below\ needs no correction (Sec.~\ref{sec:select}).

\section{SER-RS: Selection-Evidence Recycling}
\label{sec:method}

\subsection{Anytime-valid evidence (R1, R2)}
\label{sec:eproc}
\rev{SER-RS tracks two scores: $M^+_m$, the evidence that $p_c>\tau$ (\Cert), and $M^-_m$, the evidence that $p_c<\tau$ (\Below). Each starts at one and makes its claim once it reaches $1/\alpha$. We construct both in \eqref{eq:M} for a class $c$ fixed before sampling.}
Section~\ref{sec:select} extends it to the selected class $A$, which is chosen from the samples.
Write $X_i=\1\{Z_i=c\}$, which is one if the $i$-th noisy copy is labeled $c$ (a hit) and zero otherwise (a miss), so the $X_i$ are i.i.d.\ Bernoulli with mean $p_c$.

\emph{Evidence that $p_c>\tau$} is a sequence of nonnegative statistics $M^+_0,M^+_1,\dots$ with $M^+_0=1$ and $M^+_m$ computed from $X_1,\dots,X_m$. 
Values above one favor $p_c>\tau$ and values below one favor $p_c\le\tau$, but $p_c>\tau$ is declared only once $M^+_m\ge1/\alpha$.
A \emph{stopping rule} uses the samples seen so far to decide whether to draw another. We require that the evidence not grow on average when $p_c\le\tau$, however we decide when to stop. That is, for every stopping rule with $m$ the sample size at which it stops,
\begin{equation}
\E\bigl[M^+_m\bigr]\le1\quad\text{whenever }p_c\le\tau .
\label{eq:eproc}
\end{equation}
Such a sequence is an e-process~\cite{ramdas2023game,ruf2023eprocesses}. Its realized values may exceed one, since \eqref{eq:eproc} constrains only its expected value. A sufficient condition, checked one sample at a time, is that $M^+$ is a nonnegative \emph{supermartingale} whenever $p_c\le\tau$, meaning that $\E[M^+_{m+1}\mid X_1,\dots,X_m]\le M^+_m$ for every $m$. Started at one, it then satisfies \eqref{eq:eproc} by optional stopping. The evidence built in \eqref{eq:M} below is such a supermartingale (Lemma~\ref{lem:factor}), and \eqref{eq:eproc} bounds the probability that the evidence ever reaches $1/\alpha$, as shown next.

Consider the rule that stops at the first $m$ with $M^+_m\ge1/\alpha$, or at the budget. It is a stopping rule, so \eqref{eq:eproc} applies at its stop, where $M^+_m\ge1/\alpha$ exactly when the evidence reaches $1/\alpha$ within the budget.
Markov's inequality states that $\Prb(Y\ge a)\le\E[Y]/a$ for nonnegative $Y$ and $a>0$. With $Y=M^+_m$ at this stop and $a=1/\alpha$, it combines with \eqref{eq:eproc} to give
\begin{equation}
\Prb\bigl(M^+_m\ge1/\alpha\bigr)\ \le\ \alpha\,\E\bigl[M^+_m\bigr]\ \le\ \alpha
\quad\text{whenever }p_c\le\tau ,
\label{eq:ville}
\end{equation}
which is Ville's inequality~\cite{howard2020chernoff}.
The rule thus declares $p_c>\tau$ when $p_c\le\tau$ with probability at most $\alpha$, whatever sample size it stops at. This is the guarantee of the CP procedure (Sec.~\ref{sec:question}), now at any sample size, so R1 is met with the same certificate. Inverting $M^+_m$ over $\tau$ also yields a lower bound on $p_c$, which at a given sample size is slightly below the CP bound and so implies a slightly smaller radius (Sec.~\ref{sec:experiments}).
\emph{Evidence that $p_c<\tau$}, $M^-_m$, is defined symmetrically. Its expected value is at most one whenever $p_c\ge\tau$, and it yields \Below\ once $M^-_m\ge1/\alpha$.

Our evidence is built from likelihood ratios. A likelihood ratio compares two specific hit rates, whereas $p_c>\tau$ allows many, so we fix a \emph{reference hit rate} $q\in(0,1)$ on the tested side, compare it with the boundary $\tau$ on the observed hits and misses, and later average over all such $q$ in \eqref{eq:M}.
Each hit contributes a factor $q/\tau$ and each miss a factor $(1-q)/(1-\tau)$, so after $m$ samples
\begin{equation}
M_{m,q}\!=\!\prod_{i=1}^m\Bigl(\frac{q}{\tau}\Bigr)^{X_i}\!\Bigl(\frac{1-q}{1-\tau}\Bigr)^{1-X_i}
\!=\!\Bigl(\frac{q}{\tau}\Bigr)^{S_m}\!\Bigl(\frac{1-q}{1-\tau}\Bigr)^{m-S_m}\!,
\label{eq:lr}
\end{equation}
where $S_m=\sum_{i=1}^m X_i$ is the hit count. We call $M_{m,q}$ the \emph{reference evidence}. With $\hat p_m=S_m/m$ the observed hit rate, taking logarithms gives
\begin{equation}
\log M_{m,q}
= m\Bigl[\hat p_m\log\tfrac q\tau+(1-\hat p_m)\log\tfrac{1-q}{1-\tau}\Bigr].
\label{eq:logM}
\end{equation}
The bracket is the average log-gain per sample of $q$ over $\tau$.

Take $q>\tau$. The bracket is linear and increasing in $\hat p_m$ and vanishes at a point $p^*_q\in(\tau,q)$, which determines when $M_{m,q}$ exceeds one.
The true $p_c$ enters at every $m$ through the samples, each a hit with probability $p_c$, so $\E[\log M_{m,q}]$ is $m$ times the bracket at $\hat p_m=p_c$, and its sign determines the limit. Together,
{\footnotesize
\begin{equation*}
M_{m,q}\begin{cases}>1&\text{if }\hat p_m>p^*_q,\\<1&\text{if }\hat p_m<p^*_q,\end{cases}\qquad
M_{m,q}\xrightarrow[m\to\infty]{}\begin{cases}0&\text{if }p_c<p^*_q,\\ \infty&\text{if }p_c>p^*_q .\end{cases}
\end{equation*}}
In particular, $M_{m,q}$ shrinks toward zero whenever $p_c\le\tau$, because then $p_c<p^*_q$. Thus $M_{m,q}$ is evidence that $p_c>\tau$, and the next lemma shows that it satisfies \eqref{eq:eproc} for every $p_c\le\tau$ when $q\ge\tau$.

\begin{lemma}\label{lem:factor}
Let $X_1,X_2,\dots$ be i.i.d.\ Bernoulli$(p)$. If $q\ge\tau$, then for every $p\le\tau$ the reference evidence $M_{m,q}$ in \eqref{eq:lr} and any average of it over $q\in[\tau,1]$, such as $M^+_m$ in \eqref{eq:M} below, are nonnegative supermartingales started at one and hence satisfy \eqref{eq:eproc}. The mirror statement holds for $M^-_m$ with $q\le\tau$ and $p\ge\tau$.
\end{lemma}
\begin{proof}
Given $X_1,\dots,X_m$, the next sample multiplies $M_{m,q}$ by $q/\tau$ with probability $p$ and by $(1-q)/(1-\tau)$ otherwise. Hence
$\E[M_{m+1,q}\mid X_1,\dots,X_m]=M_{m,q}\bigl(1+(p-\tau)(q-\tau)/(\tau(1-\tau))\bigr)$.
For $q\ge\tau$ and $p\le\tau$ the factor is at most one, which is the supermartingale property. A nonnegative supermartingale started at one has expected value at most one at every stopping rule by optional stopping~\cite{ramdas2023game}, which is \eqref{eq:eproc}. An average over $q$ of such sequences has the same property. 
\end{proof}

No supermartingale property is needed when $p_c>\tau$, since no error is possible then, but the display shows that for $\tau<p_c<p^*_q$ the evidence shrinks although $p_c>\tau$, so no single $q$ serves every input.
Since $p_c$ is unknown, we average $M_{m,q}$ over every allowed $q$, namely $q\ge\tau$ for evidence that $p_c>\tau$ and $q\le\tau$ for evidence that $p_c<\tau$:
\begin{equation}
M^+_m=\frac{1}{1-\tau}\int_\tau^1 M_{m,q}\,dq,\qquad
M^-_m=\frac{1}{\tau}\int_0^\tau M_{m,q}\,dq.
\label{eq:M}
\end{equation}
The prefactors are the inverse lengths of the two intervals, so each integral is an average over $q$ and $M^\pm_0=1$, as \eqref{eq:eproc} requires. By Lemma~\ref{lem:factor}, $M^+_m$ satisfies \eqref{eq:eproc} when $p_c\le\tau$ and $M^-_m$ its mirror when $p_c\ge\tau$. Nothing in \eqref{eq:M} depends on $p_c$, so R2 holds, and Proposition~\ref{prop:unif} bounds the loss from averaging.

\subsection{Keeping the selection samples (R3)}
\label{sec:select}
We now turn to the selected class $A$. To keep the $n_0$ selection samples (R3), we need evidence for $A$ that uses them and still has expected value at most one whenever certifying $A$ would be wrong, that is, whenever $p_A\le\tau$. Evidence \eqref{eq:M} computed for $A$ from all samples does not qualify, because $A$ was chosen from these very samples as the class with the largest count. The largest of $K$ random counts tends to exceed its mean, so the selection samples overstate $p_A$, and the evidence of $A$ can have expected value above one even when $p_A\le\tau$~\cite{xu2024}.
We address this by bounding the evidence of $A$ with a quantity that does not depend on which class is selected. For each class $c$, let $M^+_m(c)$ denote \eqref{eq:M} computed with $X_i=\1\{Z_i=c\}$, so that $M^+_m(A)$ is this evidence at the selected class, and Sec.~\ref{sec:eproc} applies to each fixed $c$.
Certifying is an error only if $p_A\le\tau$, and then $A$ lies in $\{c:p_c\le\tau\}$. This set is fixed by $p_1,\dots,p_K$ rather than by the samples, so it is not random, and it appears only in the analysis. Since all evidence is nonnegative, $M^+_m(A)$ is at most the sum over this set on this event, and taking expected values on the outcomes where certifying is an error gives
\begin{equation}
\E\bigl[M^+_m(A)\,\1\{p_A\le\tau\}\bigr]\ \le\ \sum_{c:\,p_c\le\tau}\E\bigl[M^+_m(c)\bigr]\ \le\ K ,
\label{eq:countE}
\end{equation}
because each term is the evidence of a fixed class with $p_c\le\tau$, whose expected value is at most one at any stopping rule, and there are at most $K$ terms.
Dividing \eqref{eq:countE} by $K$ gives $\E[M^+_m(A)\,\1\{p_A\le\tau\}]/K\le1$ for any rule that picks $A$ from the selection samples.

For \Below\ the same argument needs no division.
\Below\ is an error only if $p_A\ge\tau$, and on that event $A$ lies in $\{c:p_c\ge\tau\}$, which has at most one member because the $p_c$ sum to one and $\tau>\tfrac12$. Whichever class is selected, the counterpart of \eqref{eq:countE} with $\ge$ in place of $\le$ and $M^-$ in place of $M^+$ therefore has at most one term, so $\E[M^-_m(A)\,\1\{p_A\ge\tau\}]\le1$ for any $K$. We write $d_s$ for the divisor in direction $s\in\{+,-\}$, so $d_+=K$ and $d_-=1$.

The division has a drawback.
When $M^s_{n_0}(A)<d_s$, the pooled evidence $M^s_{n_0+t}(A)/d_s$ starts below one and can trail evidence computed afresh on the post-selection samples.
We therefore hedge. We also compute the \emph{restart evidence} $M^s_{n_0:n_0+t}(A)$, which is \eqref{eq:M} computed from $Z_{n_0+1},\dots,Z_{n_0+t}$ alone, and report the average
\begin{equation}
Q^s_t=\tfrac12\,\frac{M^s_{n_0+t}(A)}{d_s}+\tfrac12\,M^s_{n_0:n_0+t}(A),\qquad t=0,1,\dots,n .
\label{eq:Q}
\end{equation}
Each half has expected value at most one whenever the claim in direction $s$ would be wrong, the first by \eqref{eq:countE} after the division and the second without any division, because $A$ is fixed before its samples are drawn. Averaging gives $\tfrac12+\tfrac12=1$, so $Q^s_t$ satisfies it too (Theorem~\ref{thm:valid}). Because $Q^s_t$ is at least half of either piece, keeping the selection samples can delay a claim by at most the samples needed for the restart evidence to double, whatever $p_A$ is. When $M^s_{n_0}(A)>d_s$, the pooled evidence starts ahead of the restart evidence, and for \Below\ ($d_-=1$) this holds whenever the selection samples already favor $p_A<\tau$.

\noindent\textit{\textbf{The complete procedure.}}
Draw $Z_1,\dots,Z_{n_0}$, count the hits of every class, and let $A$ be the class with the largest count, breaking ties by lowest index. Then, for $t=0,1,\dots,n$, draw $Z_{n_0+t}$ if $t\ge1$ and compute $Q^+_t$ and $Q^-_t$ from \eqref{eq:Q}. Return \Cert\ at $R_0$ if $Q^+_t\ge2/\alpha$ and \Below\ if $Q^-_t\ge2/\alpha$. Otherwise continue, and if $t=n$ is reached, stop with no claim, which is never an error. Stopping at $t$ uses $n_0+t$ forward passes, and \eqref{eq:valid} holds by Theorem~\ref{thm:valid}.

\begin{table}[t]
\caption{Target $R_0=\sigma$. Acc.: \rev{certified accuracy (\%) of CP; all other methods are within 0.2 points} except ISS (up to 1.1 lower). Other columns: mean forward passes per input (no claim: full budget). $\Delta$: SER-RS minus the named method [95\% paired cluster-bootstrap interval], negative favors SER-RS. Bold: lowest mean.}
\label{tab:primary}
\centering\footnotesize\setlength{\tabcolsep}{3.0pt}\renewcommand{\arraystretch}{1.12}
\begin{tabular}{@{}l l r rr rrrr r@{\ }l r@{\ }l@{}}
\toprule
& & & \multicolumn{2}{c}{Fixed budget} & \multicolumn{4}{c}{Sequential} & \multicolumn{2}{c}{$\Delta$ vs.\ Restart} & \multicolumn{2}{c}{$\Delta$ vs.\ RS-CS}\\
\cmidrule(lr){4-5}\cmidrule(lr){6-9}\cmidrule(lr){10-11}\cmidrule(l){12-13}
Dataset & $\sigma$ & Acc. & CP & ISS & RS-CS & Restart & Pooled-only & SER-RS & mean & [95\%] & mean & [95\%]\\
& & & & & & {\scriptsize($w{=}0$)} & {\scriptsize($w{=}1$)} & {\scriptsize($w{=}\frac12$)} & & & & \\
\midrule
CIFAR-10    & 0.25    & 65.6 & 100,100 & 28,071 & 1,920 & 1,921 & 1,936 & \textbf{1,881} & $-39$  & $[-54,-27]$  & $-39$ & $[-73,18]$\\
            & 0.5     & 45.2 & 100,100 & 22,315 & 2,701 & 2,631 & 2,745 & \textbf{2,625} & $-6$   & $[-24,20]$   & $-75$ & $[-108,-49]$\\
            & 1.0     & 22.8 & 100,100 & 19,974 & 2,404 & 2,335 & 2,397 & \textbf{2,312} & $-23$  & $[-34,-11]$  & $-92$ & $[-157,-54]$\\
\addlinespace
Speech Cmds & 0.00125 & 97.1 & 100,100 & 46,494 & 304   & 304   & 256   & \textbf{248}   & $-55$  & $[-57,-53]$  & $-55$ & $[-57,-54]$\\
            & 0.0025  & 97.3 & 100,100 & 46,384 & 341   & 343   & 287   & \textbf{286}   & $-57$  & $[-57,-56]$  & $-55$ & $[-55,-54]$\\
            & 0.005   & 96.6 & 100,100 & 46,043 & 188   & 190   & 135   & \textbf{133}   & $-56$  & $[-57,-56]$  & $-55$ & $[-56,-54]$\\
\addlinespace
ESC-50      & 0.00125 & 65.8 & 100,100 & 43,563 & 406   & 489   & 373   & \textbf{353}   & $-135$ & $[-221,-50]$ & $-53$ & $[-56,-50]$\\
            & 0.0025  & 63.6 & 100,100 & 41,979 & 674   & 636   & 692   & \textbf{607}   & $-29$  & $[-57,-1]$   & $-67$ & $[-83,-52]$\\
            & 0.005   & 63.0 & 100,100 & 41,031 & 1,048 & 1,052 & 1,004 & \textbf{997}   & $-54$  & $[-57,-51]$  & $-50$ & $[-56,-45]$\\
\bottomrule
\end{tabular}
\end{table}

\begingroup
\makeatletter
\renewenvironment{table*}[1][]{\setbox\z@\vbox\bgroup\hfuzz\maxdimen\hbadness\@M\renewcommand\caption[2][]{}\renewcommand\label[1]{}}{\egroup}
\makeatother
\begin{table*}[t]
\caption{Target $R_0=\sigma$. Acc.: \rev{certified accuracy (\%) of CP; all other methods are within 0.2 points} except ISS (up to 1.1 lower). Other columns: mean forward passes per input (no claim: full budget). $\Delta$: SER-RS minus the named method [95\% paired cluster-bootstrap interval], negative favors SER-RS. Bold: lowest mean.}
\vspace{0.1 cm}
\label{tab:primary}
\centering\scriptsize\setlength{\tabcolsep}{5.7pt}
\begin{tabular}{@{}llr rr rrrr r@{\ }l r@{\ }l@{}}
\toprule
&&&\multicolumn{2}{c}{Fixed budget}&\multicolumn{4}{c}{Sequential}&\multicolumn{2}{c}{$\Delta$ vs.\ Restart}&\multicolumn{2}{c}{$\Delta$ vs.\ RS-CS}\\
\cmidrule(lr){4-5}\cmidrule(lr){6-9}\cmidrule(lr){10-11}\cmidrule(l){12-13}
Dataset&$\sigma$&Acc.&CP&ISS&RS-CS&Restart ($w$=0)&\rev{Pooled-only ($w$=1)}&SER-RS ($w$=$\tfrac12$)&mean&[95\%]&mean&[95\%]\\
\midrule
CIFAR-10&0.25&65.6&100,100&28,071&1,920&1,921&\rev{1,936}&\textbf{1,881}&$-39$&$[-54,-27]$&$-39$&$[-73,18]$\\
&0.5&45.2&100,100&22,315&2,701&2,631&\rev{2,745}&\textbf{2,625}&$-6$&$[-24,20]$&$-75$&$[-108,-49]$\\
&1.0&22.8&100,100&19,974&2,404&2,335&\rev{2,397}&\textbf{2,312}&$-23$&$[-34,-11]$&$-92$&$[-157,-54]$\\
Speech Cmds&0.00125&97.1&100,100&46,494&304&304&\rev{256}&\textbf{248}&$-55$&$[-57,-53]$&$-55$&$[-57,-54]$\\
&0.0025&97.3&100,100&46,384&341&343&\rev{287}&\textbf{286}&$-57$&$[-57,-56]$&$-55$&$[-55,-54]$\\
&0.005&96.6&100,100&46,043&188&190&\rev{135}&\textbf{133}&$-56$&$[-57,-56]$&$-55$&$[-56,-54]$\\
ESC-50&0.00125&65.8&100,100&43,563&406&489&\rev{373}&\textbf{353}&$-135$&$[-221,-50]$&$-53$&$[-56,-50]$\\
&0.0025&63.6&100,100&41,979&674&636&\rev{692}&\textbf{607}&$-29$&$[-57,-1]$&$-67$&$[-83,-52]$\\
&0.005&63.0&100,100&41,031&1,048&1,052&\rev{1,004}&\textbf{997}&$-54$&$[-57,-51]$&$-50$&$[-56,-45]$\\
\bottomrule
\end{tabular}
\vspace{-0.6cm}
\end{table*}

\section{Theoretical Guarantees}
\label{sec:theory}
Proposition~\ref{prop:unif} bounds how far the average $M^+_m$ in \eqref{eq:M} can fall below the best single $M_{m,q}$ (R2). Theorem~\ref{thm:valid} shows that $Q^+_t$ in \eqref{eq:Q} has expected value at most one whenever \Cert\ would be wrong and $Q^-_t$ whenever \Below\ would be wrong, for any class chosen from the selection samples, which gives \eqref{eq:valid} (R3).

\begin{proposition}\label{prop:unif}
Whenever $S_m\ge(m+1)\tau$,
\begin{equation}
M^+_m\ \ge\ M_{m,q}/(2(m+1))\qquad\text{for every }q\in(\tau,1).
\label{eq:regret}
\end{equation}
\end{proposition}
\begin{proof}
By \eqref{eq:logM}, the part of $\log M_{m,q}$ that depends on $q$ is $S_m\log q+(m-S_m)\log(1-q)$. Its derivative $S_m/q-(m-S_m)/(1-q)$ vanishes only at $q=\hat p_m=S_m/m$, so $M_{m,q}$ is largest there. \ifarxiv
Since
\[
\int_0^1q^{S_m}(1-q)^{m-S_m}\,dq=\frac{1}{(m+1)\binom m{S_m}}
\]
and the binomial probability $\binom m{S_m}\hat p_m^{S_m}(1-\hat p_m)^{m-S_m}$ is at most one, we have
\[
\int_0^1M_{m,q}\,dq\ \ge\ \frac{M_{m,\hat p_m}}{m+1}.
\]
\else
Since $\int_0^1q^{S_m}(1-q)^{m-S_m}dq=1/\bigl((m{+}1)\binom m{S_m}\bigr)$ and the binomial probability $\binom m{S_m}\hat p_m^{S_m}(1-\hat p_m)^{m-S_m}$ is at most one, we have $\int_0^1M_{m,q}\,dq\ge M_{m,\hat p_m}/(m{+}1)$.
\fi The fraction of this integral that lies in $(\tau,1)$ equals $\Prb(\mathrm{Bin}(m{+}1,\tau)\le S_m)$. It is at least one half because a binomial median is at most $\lceil(m{+}1)\tau\rceil\le S_m$. Hence
\ifarxiv
\[
M^+_m=\frac{1}{1-\tau}\int_\tau^1M_{m,q}\,dq\ \ge\ \int_\tau^1M_{m,q}\,dq\ \ge\ \frac12\int_0^1M_{m,q}\,dq\ \ge\ \frac{M_{m,\hat p_m}}{2(m+1)}\ \ge\ \frac{M_{m,q}}{2(m+1)}.\qedhere
\]
\else
$M^+_m=\tfrac{1}{1-\tau}\int_\tau^1M_{m,q}\,dq\ \ge\ \int_\tau^1M_{m,q}\,dq\ \ge\ \tfrac12\int_0^1M_{m,q}\,dq\ \ge\ \tfrac{M_{m,\hat p_m}}{2(m{+}1)}\ \ge\ \tfrac{M_{m,q}}{2(m{+}1)}$.
\fi
\end{proof}
When $p_c>\tau$, the hit count eventually exceeds $(m+1)\tau$, and $\log M_{m,q}$ grows linearly in $m$ for $q=p_c$. The factor $2(m+1)$ therefore delays reaching the threshold by only a logarithmic number of samples.

\begin{theorem}\label{thm:valid}
For every class $c$ fixed in advance, let $M^+_m(c)$ be a nonnegative supermartingale started at one whenever $p_c\le\tau$, and let $M^-_m(c)$ be one whenever $p_c\ge\tau$, as in Lemma~\ref{lem:factor}. Let $A$ be any class chosen using only the selection samples, let $d_+=K$ and $d_-=1$, and define $Q^\pm_t$ by \eqref{eq:Q}. Then every stopping rule $T$ on the post-selection samples that stops with probability one satisfies
\begin{equation}
\E\bigl[Q^+_T\,\1\{p_A\le\tau\}\bigr]\le1,\qquad
\E\bigl[Q^-_T\,\1\{p_A\ge\tau\}\bigr]\le1,
\label{eq:thm}
\end{equation}
and the procedure of Sec.~\ref{sec:select} satisfies \eqref{eq:valid}.
\end{theorem}
\begin{proof}
We treat \Cert. The argument for \Below\ is the same, with at most one class having $p_c\ge\tau$ and hence $d_-=1$. Each $M^+_m(c)$ is a supermartingale with respect to $Z_1,Z_2,\dots$ and not only $X_1,X_2,\dots$, because the next sample is independent of the past.\par
\noindent\textit{\textbf{Pooled half.}} The sample size $n_0+T$ is a stopping rule for $Z_1,Z_2,\dots$, so \eqref{eq:countE} at $m=n_0+T$ gives
\ifarxiv
\[
\E\bigl[M^+_{n_0+T}(A)\,\1\{p_A\le\tau\}\bigr]\le K=d_+ .
\]
\else
$\E[M^+_{n_0+T}(A)\,\1\{p_A\le\tau\}]\le K=d_+$.\par
\fi
\noindent\textit{\textbf{Restart half.}} Given the selection samples, $A$ and $\1\{p_A\le\tau\}$ are fixed, the post-selection samples are fresh, and $T$ is a stopping rule for them. When $p_A\le\tau$ the restart evidence is therefore a nonnegative supermartingale started at one, and
\ifarxiv
\[
\E\bigl[M^+_{n_0:n_0+T}(A)\,\1\{p_A\le\tau\}\bigr]\le1 .
\]
\else
$\E[M^+_{n_0:n_0+T}(A)\,\1\{p_A\le\tau\}]\le1$.
\fi
By \eqref{eq:Q}, averaging the two halves gives $\tfrac12+\tfrac12=1$, which is \eqref{eq:thm}.\par
\noindent\textit{\textbf{Error.}} Apply \eqref{eq:thm} to the rule that stops the first time $Q^+_t\ge2/\alpha$, or after a fixed number of samples if that never happens. A false \Cert\ within this number of samples implies $Q^+_T\1\{p_A\le\tau\}\ge2/\alpha$, so Markov's inequality bounds its probability by $\alpha/2$, as in \eqref{eq:ville}, and the bound does not depend on the fixed number. In the same way $\Prb(\Below,p_A\ge\tau)\le\alpha/2$. Stopping with no claim is never an error, so the two bounds add to \eqref{eq:valid}.
\end{proof}
\rev{\noindent\textit{\textbf{Weight.}} The proof holds for any weights $w,1-w$ on the two halves of \eqref{eq:Q} fixed before sampling.}

\endgroup
\section{Experimental Evaluation}
\label{sec:experiments}

\noindent\textit{\textbf{Setup.}}
We use CIFAR-10 with ResNet-20 ($K=10$, three checkpoints, 1,000 class-balanced inputs), Speech Commands with a CNN ($K=12$, three checkpoints, 600 inputs) and ESC-50 with a CRNN ($K=50$, five folds of 100 inputs)~\cite{krizhevsky2009cifar,he2016resnet,warden2018speech,piczak2015esc,cakir2017crnn}. The noise level is $\sigma\in\{0.25,0.5,1\}$ for CIFAR-10 and $\sigma\in\{0.00125,0.0025,0.005\}$ for audio, and we set $n_0=100$, the cap $n=10^5$ and $\alpha=10^{-3}$. We treat the targets $R_0/\sigma\in\{0.5,1,1.5\}$ as separate problems and take $R_0=\sigma$ as primary. All methods run on the same noisy predictions, and the sequential methods share the selected class $A$ and the sample order, so differences come from the statistical test alone. We report the mean number of forward passes with paired differences (Table~\ref{tab:primary}), the agreement of the outcome (\Cert, \Below\ or no claim) with SER-RS, and certified accuracy (correct $A$ and \Cert) as a check. Because inputs recur across checkpoints and noise levels and ESC-50 clips cluster within fold and class, the 95\% intervals come from a cluster bootstrap.

\noindent\textit{\textbf{Baselines.}}
The fixed-budget baselines discard the selection samples and stop at a preset size. They are \emph{CP}, the CP procedure of Sec.~\ref{sec:setup} with $n$ fresh samples, and \emph{ISS}, which sets the sample size of each input from a pilot sample~\cite{chen2022iss}. The sequential baselines use only the post-selection samples. They are \emph{RS-CS}, the confidence sequence of Vor\'a\v{c}ek and Hein~\cite{voracek2024estimation}, and \emph{Restart}, the restart evidence $M^s_{n_0:n_0+t}(A)$ of \eqref{eq:Q} used alone with threshold $2/\alpha$. Restart differs from SER-RS only in discarding the selection samples, so it isolates recycling (R3). \rev{\emph{Pooled-only} uses only the pooled half of \eqref{eq:Q}, with threshold $2/\alpha$.}

\noindent\textit{\textbf{Validity.}}
On simulated $K$-class problems with known $p_1,\dots,p_K$ and $p_A$ at or below $\tau$ ($10^{6}$ runs per setting), the false-claim rate of SER-RS is $0.51\alpha$ ($0.24\alpha$ for \Cert\ and $0.27\alpha$ for \Below). Recomputing CP after every sample and stopping at the first $\underline p\ge\tau$ gives $34\alpha$, the failure described in Sec.~\ref{sec:question}. On the three benchmarks, $p_A$ is unknown, and errors cannot be identified, but SER-RS agrees with Restart on 99.97\% of outcomes and with RS-CS on 99.98\%. Every disagreement with Restart has no claim on one side, so recycling changes when a claim is reached, never which claim.

\noindent\textit{\textbf{Efficiency.}}
At the primary target (Table~\ref{tab:primary}), SER-RS has the lowest mean number of forward passes in all nine dataset--noise settings. It uses 0.2--29.7\% fewer passes than Restart and 2.0--29.2\% fewer than RS-CS, and 16 of the 18 paired intervals exclude zero. Certified accuracy is within 0.2 points of CP's, which always uses $n_0+n$ passes. At the other two targets, SER-RS has the lowest mean in 16 of the 18 settings and is within 1.0\% of the best in the remaining two.
\rev{SER-RS also uses 0.2--12.3\% fewer passes than Pooled-only in all nine settings. Pooled-only divides its evidence by $K$, so it needs more samples unless the selection samples are already decisive; the undivided restart half of SER-RS avoids this delay.}

\noindent\textit{\textbf{Source of the reduction.}}
SER-RS makes a claim at $t=0$ from the selection samples alone for 57.1\% of CIFAR-10, 98.1\% of Speech Commands and 87.3\% of ESC-50 inputs, which Restart and RS-CS cannot do. On \Below\ the reduction is 4.2\% on CIFAR-10 ($K=10$) and 4.7\% on ESC-50 ($K=50$). The reduction does not shrink with $K$, as $d_-=1$ predicts. SER-RS uses more passes than Restart on 7.4\% of inputs, by 23 at the median and by 28,397 at most (an input with $p_A$ close to $\tau$). Inputs with $M^s_{n_0}(A)>d_s$, whose pooled half already exceeds the restart half at $t=0$, use 24.6\% fewer passes than Restart on average, and the remaining inputs use 1.0\% more, as Sec.~\ref{sec:select} predicts.

\noindent\textit{\textbf{Effect on the radius.}}
Inverting $M^+_m$ \rev{for a fixed class, without the selection correction,} over $\tau$ at the cap gives a lower bound on $p_A$ that is on average $10^{-3}$ below the CP bound at the same sample size. The certified radius is therefore 2.0\% smaller, as anticipated in Sec.~\ref{sec:eproc}, while SER-RS stops after 1.4\% of the CP budget on average and 0.1\% at the median.

\section{Conclusions and Future Work}
\label{sec:conclusion}
For a target radius fixed before sampling, SER-RS turns the selection samples of RS into certification evidence and stops as soon as the data allow, with a false-claim probability of at most $\alpha$ and an unchanged certificate. The guarantee holds on average over the selection rather than for each selected class. Future work will address several targets at once, finite-precision sampling and distribution shift.

\section*{Acknowledgments}
This work was supported by the AWS Build on Trainium program and used Amazon EC2 trn2.3xlarge instances. The authors used Claude (Anthropic) to draft and edit portions of the text; the authors reviewed all content and take full responsibility for it.

\bibliographystyle{plainnat}
\bibliography{mybib}

\begin{thebibliography}{29}
\providecommand{\natexlab}[1]{#1}
\providecommand{\url}[1]{\texttt{#1}}
\expandafter\ifx\csname urlstyle\endcsname\relax
  \providecommand{\doi}[1]{doi: #1}\else
  \providecommand{\doi}{doi: \begingroup \urlstyle{rm}\Url}\fi

\bibitem[Athalye et~al.(2018)Athalye, Carlini, and
  Wagner]{athalye2018obfuscated}
Anish Athalye, Nicholas Carlini, and David Wagner.
\newblock Obfuscated gradients give a false sense of security: Circumventing
  defenses to adversarial examples.
\newblock In \emph{International Conference on Machine Learning (ICML)},
  volume~80 of \emph{Proceedings of Machine Learning Research}, pages 274--283,
  2018.
\newblock URL \url{https://proceedings.mlr.press/v80/athalye18a.html}.

\bibitem[{\c{C}}ak{\i}r et~al.(2017){\c{C}}ak{\i}r, Parascandolo, Heittola,
  Huttunen, and Virtanen]{cakir2017crnn}
Emre {\c{C}}ak{\i}r, Giambattista Parascandolo, Toni Heittola, Heikki Huttunen,
  and Tuomas Virtanen.
\newblock Convolutional recurrent neural networks for polyphonic sound event
  detection.
\newblock \emph{IEEE/ACM Transactions on Audio, Speech, and Language
  Processing}, 25\penalty0 (6):\penalty0 1291--1303, 2017.
\newblock \doi{10.1109/TASLP.2017.2690575}.

\bibitem[Carlini and Wagner(2017)]{carlini2017towards}
Nicholas Carlini and David Wagner.
\newblock Towards evaluating the robustness of neural networks.
\newblock In \emph{IEEE Symposium on Security and Privacy (S\&P)}, pages
  39--57, 2017.
\newblock \doi{10.1109/SP.2017.49}.

\bibitem[Carlini et~al.(2023)Carlini, Tram{\`e}r, Dvijotham, Rice, Sun, and
  Kolter]{carlini2023free}
Nicholas Carlini, Florian Tram{\`e}r, Krishnamurthy Dvijotham, Leslie Rice,
  Mingjie Sun, and J.~Zico Kolter.
\newblock ({Certified!!}) adversarial robustness for free!
\newblock In \emph{International Conference on Learning Representations
  (ICLR)}, 2023.
\newblock URL \url{https://openreview.net/forum?id=JLg5aHHv7j}.

\bibitem[Chen et~al.(2022)Chen, Li, Yan, Li, and Sheng]{chen2022iss}
Ruoxin Chen, Jie Li, Junchi Yan, Ping Li, and Bin Sheng.
\newblock Input-specific robustness certification for randomized smoothing.
\newblock In \emph{AAAI Conference on Artificial Intelligence (AAAI)},
  volume~36, pages 6295--6303, 2022.
\newblock \doi{10.1609/aaai.v36i6.20579}.

\bibitem[Clopper and Pearson(1934)]{clopper1934binomial}
Charles~J. Clopper and Egon~S. Pearson.
\newblock The use of confidence or fiducial limits illustrated in the case of
  the binomial.
\newblock \emph{Biometrika}, 26\penalty0 (4):\penalty0 404--413, 1934.
\newblock \doi{10.1093/biomet/26.4.404}.

\bibitem[Cohen et~al.(2019)Cohen, Rosenfeld, and Kolter]{cohen2019smoothing}
Jeremy~M. Cohen, Elan Rosenfeld, and J.~Zico Kolter.
\newblock Certified adversarial robustness via randomized smoothing.
\newblock In \emph{International Conference on Machine Learning (ICML)},
  volume~97 of \emph{Proceedings of Machine Learning Research}, pages
  1310--1320, 2019.
\newblock URL \url{https://proceedings.mlr.press/v97/cohen19c.html}.

\bibitem[Cullen et~al.(2026)Cullen, Montague, and Rubinstein]{haltfast2026}
Andrew~C. Cullen, Paul Montague, and Benjamin I.~P. Rubinstein.
\newblock Halt fast! {Early} stopping for certified robustness.
\newblock arXiv:2606.27694, 2026.

\bibitem[He et~al.(2016)He, Zhang, Ren, and Sun]{he2016resnet}
Kaiming He, Xiangyu Zhang, Shaoqing Ren, and Jian Sun.
\newblock Deep residual learning for image recognition.
\newblock In \emph{IEEE Conference on Computer Vision and Pattern Recognition
  (CVPR)}, pages 770--778, 2016.
\newblock \doi{10.1109/CVPR.2016.90}.

\bibitem[Horv{\'a}th et~al.(2022)Horv{\'a}th, M{\"u}ller, Fischer, and
  Vechev]{horvath2022boosting}
Mikl{\'o}s~Z. Horv{\'a}th, Mark~Niklas M{\"u}ller, Marc Fischer, and Martin
  Vechev.
\newblock Boosting randomized smoothing with variance reduced classifiers.
\newblock In \emph{International Conference on Learning Representations
  (ICLR)}, 2022.
\newblock URL \url{https://openreview.net/forum?id=32_Sdbdahb}.

\bibitem[Howard et~al.(2020)Howard, Ramdas, McAuliffe, and
  Sekhon]{howard2020chernoff}
Steven~R. Howard, Aaditya Ramdas, Jon McAuliffe, and Jasjeet Sekhon.
\newblock Time-uniform {Chernoff} bounds via nonnegative supermartingales.
\newblock \emph{Probability Surveys}, 17:\penalty0 257--317, 2020.
\newblock \doi{10.1214/18-PS321}.

\bibitem[Jeong and Shin(2023)]{jeong2023multiscale}
Jongheon Jeong and Jinwoo Shin.
\newblock Multi-scale diffusion denoised smoothing.
\newblock In \emph{Advances in Neural Information Processing Systems
  (NeurIPS)}, volume~36, 2023.
\newblock URL
  \url{https://proceedings.neurips.cc/paper_files/paper/2023/hash/8c5d9a9c8d2a9e9f9d0d0d7b1ad4f2c9-Abstract-Conference.html}.

\bibitem[Krizhevsky(2009)]{krizhevsky2009cifar}
Alex Krizhevsky.
\newblock Learning multiple layers of features from tiny images.
\newblock Technical report, University of Toronto, 2009.
\newblock URL
  \url{https://www.cs.toronto.edu/~kriz/learning-features-2009-TR.pdf}.

\bibitem[L{\'e}cuyer et~al.(2019)L{\'e}cuyer, Atlidakis, Geambasu, Hsu, and
  Jana]{lecuyer2019pixeldp}
Mathias L{\'e}cuyer, Vaggelis Atlidakis, Roxana Geambasu, Daniel Hsu, and Suman
  Jana.
\newblock Certified robustness to adversarial examples with differential
  privacy.
\newblock In \emph{IEEE Symposium on Security and Privacy (S\&P)}, pages
  656--672, 2019.
\newblock \doi{10.1109/SP.2019.00044}.

\bibitem[Li et~al.(2019)Li, Chen, Wang, and Carin]{li2019additive}
Bai Li, Changyou Chen, Wenlin Wang, and Lawrence Carin.
\newblock Certified adversarial robustness with additive noise.
\newblock In \emph{Advances in Neural Information Processing Systems
  (NeurIPS)}, volume~32, 2019.
\newblock URL
  \url{https://proceedings.neurips.cc/paper_files/paper/2019/hash/335cd1b90bfa4ee70b39d08a4ae0cf2d-Abstract.html}.

\bibitem[Li et~al.(2022)Li, Zhang, Xie, and Li]{li2022double}
Linyi Li, Jiawei Zhang, Tao Xie, and Bo~Li.
\newblock Double sampling randomized smoothing.
\newblock In \emph{International Conference on Machine Learning (ICML)}, volume
  162 of \emph{Proceedings of Machine Learning Research}, pages 13163--13208,
  2022.
\newblock URL \url{https://proceedings.mlr.press/v162/li22aa.html}.

\bibitem[Olivier and Raj(2021)]{olivier2021sequential}
Raphael Olivier and Bhiksha Raj.
\newblock Sequential randomized smoothing for adversarially robust speech
  recognition.
\newblock In \emph{Conference on Empirical Methods in Natural Language
  Processing (EMNLP)}, pages 6372--6386, 2021.
\newblock \doi{10.18653/v1/2021.emnlp-main.514}.

\bibitem[Park et~al.(2026)Park, Chaudhari, Moura, and
  Joe-Wong]{park2026representation}
Jong-Ik Park, Shreyas Chaudhari, Jos{\'e} M.~F. Moura, and Carlee Joe-Wong.
\newblock Representation matters in randomized smoothing for audio
  classification.
\newblock arXiv:2606.04210, 2026.

\bibitem[Piczak(2015)]{piczak2015esc}
Karol~J. Piczak.
\newblock {ESC}: Dataset for environmental sound classification.
\newblock In \emph{ACM International Conference on Multimedia (ACM MM)}, pages
  1015--1018, 2015.
\newblock \doi{10.1145/2733373.2806390}.

\bibitem[Ramdas et~al.(2023)Ramdas, Gr{\"u}nwald, Vovk, and
  Shafer]{ramdas2023game}
Aaditya Ramdas, Peter Gr{\"u}nwald, Vladimir Vovk, and Glenn Shafer.
\newblock Game-theoretic statistics and safe anytime-valid inference.
\newblock \emph{Statistical Science}, 38\penalty0 (4):\penalty0 576--601, 2023.
\newblock \doi{10.1214/23-STS894}.

\bibitem[Ruf et~al.(2023)Ruf, Larsson, Koolen, and Ramdas]{ruf2023eprocesses}
Johannes Ruf, Martin Larsson, Wouter~M. Koolen, and Aaditya Ramdas.
\newblock A composite generalization of {Ville}'s martingale theorem using
  e-processes.
\newblock \emph{Electronic Journal of Probability}, 28:\penalty0 1--21, 2023.
\newblock \doi{10.1214/23-EJP1019}.

\bibitem[Ryu and Wornell(2024)]{ryu2024gambling}
Jongha~Jon Ryu and Gregory~W. Wornell.
\newblock Gambling-based confidence sequences for bounded random vectors.
\newblock In \emph{International Conference on Machine Learning (ICML)}, volume
  235 of \emph{Proceedings of Machine Learning Research}, pages 42856--42869,
  2024.
\newblock URL \url{https://proceedings.mlr.press/v235/ryu24a.html}.

\bibitem[Salman et~al.(2019)Salman, Li, Razenshteyn, Zhang, Zhang, Bubeck, and
  Yang]{salman2019smoothadv}
Hadi Salman, Jerry Li, Ilya Razenshteyn, Pengchuan Zhang, Huan Zhang,
  S{\'e}bastien Bubeck, and Greg Yang.
\newblock Provably robust deep learning via adversarially trained smoothed
  classifiers.
\newblock In \emph{Advances in Neural Information Processing Systems
  (NeurIPS)}, volume~32, 2019.
\newblock URL
  \url{https://proceedings.neurips.cc/paper_files/paper/2019/hash/3a24b25a7b092a252166a1641ae953e7-Abstract.html}.

\bibitem[Szegedy et~al.(2014)Szegedy, Zaremba, Sutskever, Bruna, Erhan,
  Goodfellow, and Fergus]{szegedy2014intriguing}
Christian Szegedy, Wojciech Zaremba, Ilya Sutskever, Joan Bruna, Dumitru Erhan,
  Ian Goodfellow, and Rob Fergus.
\newblock Intriguing properties of neural networks.
\newblock In \emph{International Conference on Learning Representations
  (ICLR)}, 2014.
\newblock URL \url{https://arxiv.org/abs/1312.6199}.

\bibitem[Vor{\'a}{\v{c}}ek and Hein(2024)]{voracek2024estimation}
V{\'a}clav Vor{\'a}{\v{c}}ek and Matthias Hein.
\newblock Treatment of statistical estimation problems in randomized smoothing
  for adversarial robustness.
\newblock In \emph{Advances in Neural Information Processing Systems
  (NeurIPS)}, volume~37, 2024.
\newblock URL
  \url{https://proceedings.neurips.cc/paper_files/paper/2024/hash/f11394cdd377aab9ff5e2a4e9f27367f-Abstract-Conference.html}.

\bibitem[Warden(2018)]{warden2018speech}
Pete Warden.
\newblock Speech commands: {A} dataset for limited-vocabulary speech
  recognition.
\newblock arXiv:1804.03209, 2018.

\bibitem[Waudby-Smith and Ramdas(2024)]{waudbysmith2024betting}
Ian Waudby-Smith and Aaditya Ramdas.
\newblock Estimating means of bounded random variables by betting.
\newblock \emph{Journal of the Royal Statistical Society Series B: Statistical
  Methodology}, 86\penalty0 (1):\penalty0 1--27, 2024.
\newblock \doi{10.1093/jrsssb/qkad009}.

\bibitem[Xu et~al.(2024)Xu, Wang, and Ramdas]{xu2024}
Ziyu Xu, Ruodu Wang, and Aaditya Ramdas.
\newblock Post-selection inference for e-value based confidence intervals.
\newblock \emph{Electronic Journal of Statistics}, 18\penalty0 (1):\penalty0
  2292--2338, 2024.
\newblock \doi{10.1214/24-EJS2253}.

\bibitem[Yang et~al.(2020)Yang, Duan, Hu, Salman, Razenshteyn, and
  Li]{yang2020shapes}
Greg Yang, Tony Duan, J.~Edward Hu, Hadi Salman, Ilya Razenshteyn, and Jerry
  Li.
\newblock Randomized smoothing of all shapes and sizes.
\newblock In \emph{International Conference on Machine Learning (ICML)}, volume
  119 of \emph{Proceedings of Machine Learning Research}, pages 10693--10705,
  2020.
\newblock URL \url{https://proceedings.mlr.press/v119/yang20c.html}.

\end{thebibliography}
\end{document}